\documentclass[10pt,twocolumn]{article}

\usepackage[margin=0.75in]{geometry}
\usepackage{newtxtext,newtxmath}\usepackage{booktabs}\usepackage{amsmath}\usepackage{graphicx}
\usepackage{microtype}\PassOptionsToPackage{hyphens}{url}\usepackage[hidelinks]{hyperref}\usepackage{xcolor}
\usepackage{placeins}\usepackage{caption}\usepackage{subcaption}
\usepackage{titlesec}
\titlespacing*{\section}{0pt}{6pt}{2pt}\titlespacing*{\subsection}{0pt}{4pt}{2pt}
\titleformat{\paragraph}[runin]{\normalfont\normalsize\bfseries}{}{0pt}{}
\titlespacing*{\paragraph}{0pt}{1.15ex plus 0.15ex minus 0.1ex}{0.5em}
\newcommand{\x}{$\times$}

\graphicspath{{figs/}{./}}

\title{\vspace{-1.5em}\bfseries Admission Before Arithmetic:\\
Scaling and Anti-Scaling in LLM Inference}
\author{Michael Gschwind, Julien Demouth, Carlo del Mundo, Trenton Starkey, Mike Houston\\
NVIDIA}
\date{}

\begin{document}\maketitle\vspace{-2.5em}

\begin{abstract}

A smaller model checkpoint leaves more GPU memory for request
state, allowing larger batches and higher serving throughput.
This can make an NVFP4 deployment faster even when its kernels
are slower at the same batch size. On H100, for example, native
FP8 arithmetic can outperform NVFP4 weights widened to BF16,
yet the smaller NVFP4 checkpoint can support enough additional
work to reverse the deployment ranking.

We explain this reversal through four resource effects.
Smaller checkpoints admit more requests, require fewer GPUs,
and reduce weight traffic; native FP4 arithmetic additionally
raises compute throughput where supported. The memory available
after loading weights determines how much request state fits.
A simple accounting relation predicts measured admission ratios
with 0.25\% median error and no fitted performance parameter.
NVFP4 provides capacity for up to $28.5\times$ as many requests
as FP8; compared with BF16, it enables deployments using up to
$4\times$ fewer GPUs and reaching up to $5.1\times$ the
throughput per GPU.

Lower precision offers smaller checkpoints, lower weight traffic,
and, with native support, faster arithmetic. Their performance
value depends on the model and workload relative to the hardware:
the same model can strain a consumer GPU yet leave ample resources
on a datacenter GPU. As those resources become sufficient, smaller
checkpoints stop enabling larger batches or fewer GPUs, and reduced
traffic and faster arithmetic yield diminishing gains. We call
this the \emph{anti-scaling boundary}.

As MoE models grow, routed experts account for most additional
parameters, while structures retained at wider precision occupy
a declining share. Narrow checkpoints therefore remain relevant
at larger model sizes. One packed NVFP4 checkpoint can execute
across NVIDIA architectures from Turing through Rubin, using
native FP4 arithmetic or software widening.

\end{abstract}

\section{Introduction}\label{sec:intro}

Model weights and request state compete for GPU memory.
Reducing weight precision leaves more memory for concurrent
requests, allowing larger batches and higher
throughput~\cite{atom,liquidgemm}. This creates a deployment-level
advantage even on GPUs without native FP4 arithmetic:
a smaller checkpoint can support a larger batch, allowing
a slower kernel to deliver higher overall throughput.
We call the capacity to keep requests resident
\emph{admission}.

The advantage ends when memory no longer limits the workload.
A smaller checkpoint then stops buying a larger batch, and
kernel performance can decide the ranking. The same principle
applies to bandwidth and compute: reducing demand helps while
that resource limits performance. This is the
\emph{anti-scaling} boundary studied here.

Separating checkpoint storage from execution precision also
simplifies heterogeneous fleets~\cite{marlin,qserve}.
One packed FP4 checkpoint can use native FP4 kernels on
Blackwell and widening kernels on earlier GPUs, much as
x86-64 software selects implementations for different
instruction-set extensions. This avoids converting,
calibrating, validating, and maintaining a separate checkpoint
for each hardware tier.

\begin{figure*}[t]\centering
\includegraphics[width=\textwidth]{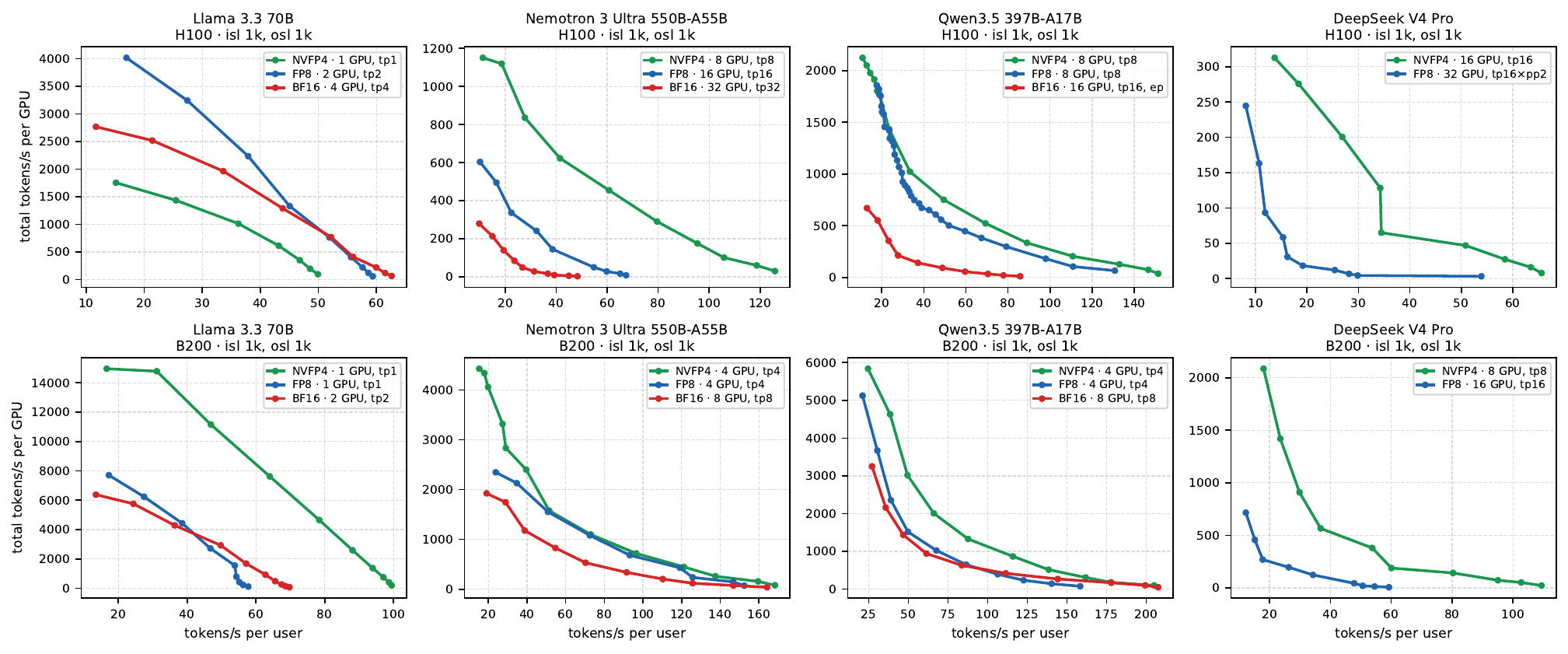}
\caption{Deployment frontiers for four models on H100 and B200. Total-token
throughput per GPU versus generated tokens per second per user (1,000 divided
by median time per output token in milliseconds), with 1k input and 1k output
tokens.}
\label{fig:fleet-panels}
\end{figure*}

Figure~\ref{fig:fleet-panels} shows the resulting deployment
rankings on H100 and B200. On H100, NVFP4 widens for execution,
yet its smaller footprint can outweigh the arithmetic advantage
of native FP8.

We separate four effects: admission increases resident work;
concentration reduces the GPU count; bandwidth demand falls
with stored weight width; and native narrow execution increases
arithmetic throughput~\cite{queue}. Each benefit ends when
the resource it relieves stops limiting performance.

Against FP8, NVFP4
admits up to 28.5\x{} as many requests. Compared with BF16, NVFP4 enables
deployments using up to 4\x{} fewer GPUs, reaches up to 5.1\x{} the throughput
per GPU, and substantially increases memory-limited context capacity for a
single request.

We evaluate five GPU architectures spanning datacenter and consumer
GPUs; dense and MoE models with full, latent and sliding-window
attention, recurrent layers~\cite{mamba}, and mixtures of those; and
models from 0.6B to 2.8T parameters.

We make three contributions:

\textbf{Performance scaling across the serving stack.}
We connect kernel performance to deployment performance through
four interacting effects: admission, concentration, bandwidth
demand, and execution. Admission and concentration change the
feasible workload and per-GPU operator shapes; weight traffic
and arithmetic support determine performance at those shapes.
This explains deployment ranking reversals across workloads
and GPU generations, including how larger feasible batches
outweigh slower equal-batch arithmetic under widened FP4,
while native FP4 adds higher arithmetic throughput.

\textbf{MoE scaling and checkpoint compression.}
We analyze scaling trends through frontier model sizes,
confirming that growth remains concentrated in routed experts.
The architectural strategy that expands expert capacity while
limiting active computation also favors adaptive compression:
FP4 compresses the growing expert population, while structures
retained at wider precision, such as routers, embeddings, and
output heads, consume a shrinking fraction of the checkpoint.

\textbf{The anti-scaling boundary.}
We measure how weight-width-driven gains change with memory headroom,
rank count, and native arithmetic support. These resource boundaries explain
why the same representation can produce a large gain on one deployment
and almost none on another.

\section{A deployment ranking reversal}
\label{sec:admission}

For compute-intensive operators on H100, native FP8 is faster than widened
NVFP4.  The deployment nevertheless reverses that ranking.
Resident checkpoint bytes determine how much request state fits; that state
capacity bounds admission; and the scheduler turns the resident workload into
token rows presented to the operators.  The smaller checkpoint can therefore
evaluate a slower equal-$M$ path at a larger feasible $M$ and deliver more
end-to-end throughput.

We distinguish four quantities linking offered load to operator execution.  \emph{Request concurrency} is the work
offered by the client.  \emph{Admission} is the maximum number of
requests that the deployment's memory and scheduler permit to reside.
\emph{Resident requests} are the requests live at an instant.
\emph{Operator batch} is the token-row dimension presented to a kernel.
During decode, each active sequence contributes approximately one row
per step.  During prefill, one admitted request can contribute many
prompt-token rows, subject to chunking and the scheduler's batched-token
limit.  Admission bounds the resident workload; serving phase and
scheduling determine the matrix shape that workload presents.

Admission bounds the resident population whose average is related to
throughput and latency by Little's law~\cite{little1961}. The memory
accounting below determines that bound before any request executes.

Packed NVFP4 weights remain narrow in persistent memory.  H100 has
native FP8 tensor cores but no native FP4 tensor core, so its W4A16 path
widens the stored operand only for execution; it does not keep a
persistent widened checkpoint.  The runtime binds operator
implementations at service startup, and different implementations can
have different execution curves and persistent resident footprints.
A mechanism control holds the model, part, rank count, request lengths,
KV-cache element, memory budget, and scheduler settings fixed while
changing the property under test.  A deployment-frontier comparison
instead retains normal runtime selection and allows each checkpoint its
best measured rank count and layout.

Deployment rankings depend on both load and the comparison metric. For
Llama3.3-70B on H100, NVFP4 delivers higher throughput per GPU at equal offered
concurrency through C32, while FP8 overtakes it by C64. This crossover is
consistent with the GEMM roofline's transition from bandwidth-sensitive small
batches toward compute-limited larger batches. At low concurrency, however,
NVFP4's throughput advantage comes with lower per-user generation rates: it can
win the equal-load comparison while losing the equal-interactivity comparison
shown in Figure~\ref{fig:fleet-panels}.
At C32, NVFP4 delivers 1,435 versus 1,330 total tokens/s/GPU,
but only 25.5 versus 45.1 generated tokens/s/user. Thus,
higher throughput at equal offered load does not imply higher
throughput at equal interactivity.

A GPU's memory is fixed.  Resident weights consume part of it, and the
remainder available after runtime reserves holds sequence state.  Each
full-length resident request requires a corresponding amount of
sequence-state memory~\cite{mqa,gqa}, so the available KV-cache capacity divided by that requirement gives the number of full-length requests the cache can hold before rounding.  Greater resident concurrency gives the scheduler more work from which to form
operator batches; larger GEMM batches amortize one weight fetch over more
arithmetic until compute throughput becomes limiting.

vLLM's paged KV cache~\cite{vllm}, which allocates request state in
blocks, reports the allocated KV-cache capacity and corresponding maximum
concurrency at startup.  Admission
is therefore an independently reported system quantity against which
the memory accounting can be tested, rather than a quantity inferred
from the same equation.

This section isolates admission: resident checkpoint footprint determines
how much workload can remain in memory before execution begins.
Sections~\ref{sec:effects} and~\ref{sec:antiscaling} treat the other resource
effects and their boundaries.

\begin{figure}[t]\centering
\includegraphics[width=0.95\columnwidth]{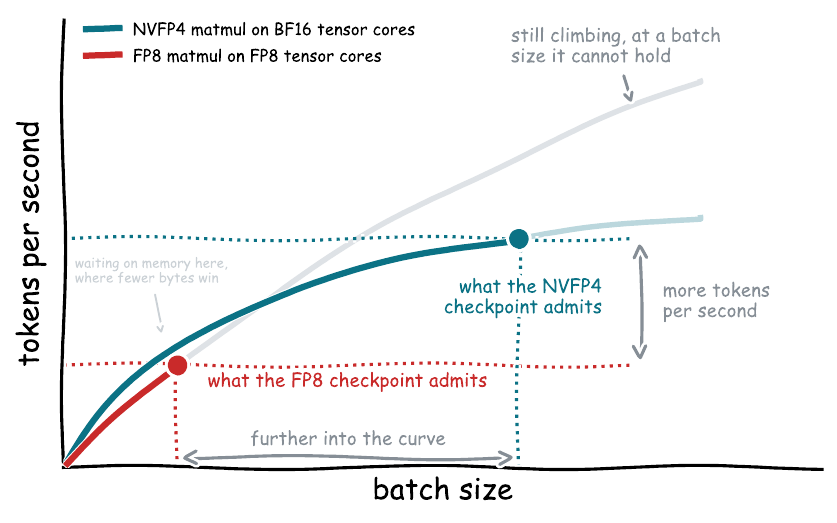}
\caption{Conceptual schematic of admission moving the feasible operating
point on an operator-performance curve.  Resident memory determines how far
the workload can move along the curve, so the fastest equal-$M$ operator
need not yield the fastest serving configuration.}
\label{fig:reach}
\end{figure}

\begin{figure*}[tp]\centering
\begin{subfigure}[t]{0.32\textwidth}\centering
\includegraphics[width=\linewidth]{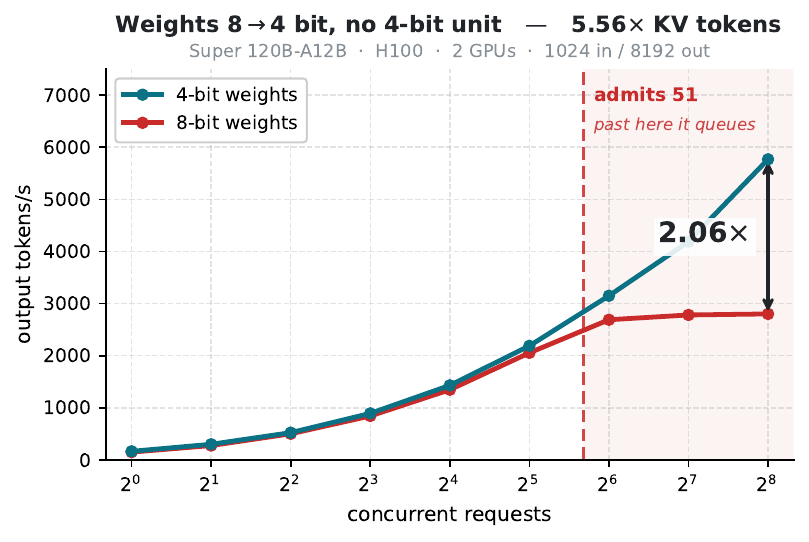}
\caption{The NVFP4 checkpoint provides capacity for 284 full-length requests against
the FP8 checkpoint's 51.}
\label{fig:dose-width}
\end{subfigure}\hfill
\begin{subfigure}[t]{0.32\textwidth}\centering
\includegraphics[width=\linewidth]{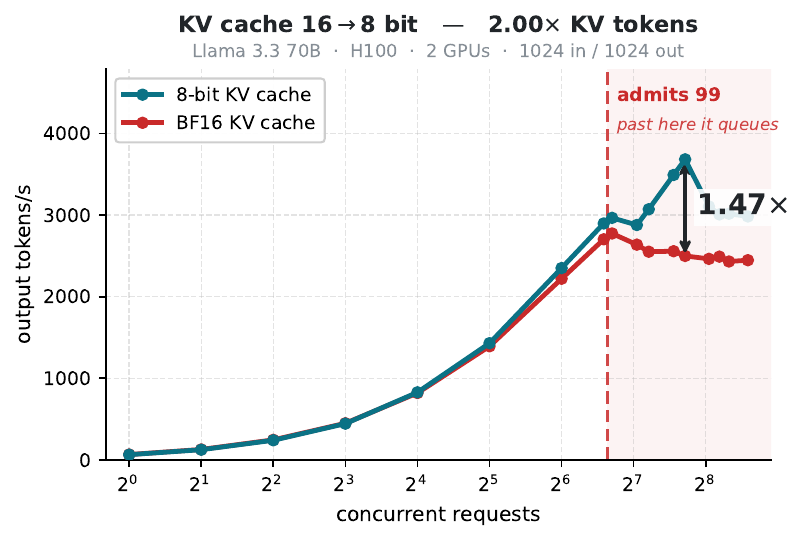}
\caption{An 8-bit KV-cache element provides capacity for 199 request-equivalents
against 16-bit's 99.}
\label{fig:dose-cache}
\end{subfigure}\hfill
\begin{subfigure}[t]{0.32\textwidth}\centering
\includegraphics[width=\linewidth]{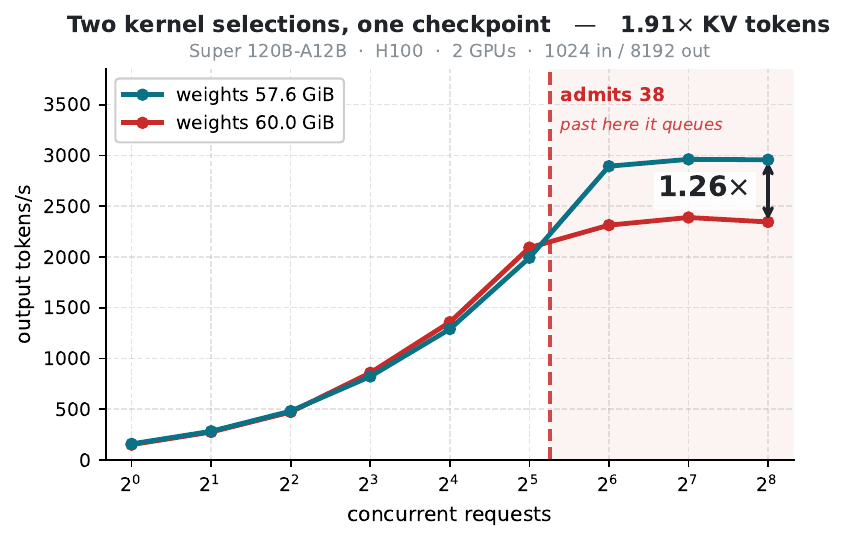}
\caption{FlashInfer-CUTLASS provides capacity for 38 full-length requests
against Marlin's 73.}
\label{fig:dose-kernel}
\end{subfigure}
\caption{\textbf{Three ways to change how many tokens the KV cache holds.} The dashed rule is the
lower-capacity configuration's own reported admission limit and the shading is where it queues.
In these controls, each curve bends near its own reported limit.}
\label{fig:dose}
\end{figure*}

Figure~\ref{fig:reach} shows the distinction: admission changes the feasible
operating point without requiring a faster equal-$M$ operator.
Figure~\ref{fig:dose-kernel} supplies a fixed-checkpoint control:
FlashInfer-CUTLASS and Marlin execute the same stored FP8 checkpoint through
different paths and have different resident-memory costs, leaving different
feasible operating points.

Nemotron 3 Super 120B-A12B on one H200 makes the
distinction concrete. The FP8 checkpoint has capacity
for 44 full-length requests at the configured sequence
limit. This is a full-length capacity rather than an
instantaneous residency threshold: continuously batched
requests may consume less state before reaching their
configured limit. NVFP4's smaller footprint raises capacity to
270 full-length requests.

The measured sweep determines where these memory ceilings become
active.  Below the FP8-constrained region, the two configurations track
in throughput and ITL; once FP8's state budget binds, its resident
decode batch stops growing while NVFP4 continues to admit work and
increase throughput.

The queue is visible in latency, but not primarily in ITL.  ITL measures
the cadence of decode for requests already being served; once admission
saturates, additional offered requests wait rather than joining that
resident batch.  TTFT includes this waiting together with prompt processing,
so it rises sharply once offered load exceeds admission capacity even while
ITL and throughput of the resident workload change little.  The iteration-level analysis in \S\ref{sec:compose} separates
prompt processing from residual waiting and overhead.

\subsection{The closed form}\label{sec:closedform}

Consider a matched weight-format comparison with identical per-request
state requirements and equal non-weight reserves. GPU memory is then
divided between resident weights, the KV cache, and that common reserve.  A smaller checkpoint therefore increases KV-cache capacity
by the reduction in resident weight footprint.  Because the two
configurations use the same bytes per request, that per-request cost cancels
in their admission ratio:
\[
\frac{\mathrm{admits}_{\rm narrow}}
     {\mathrm{admits}_{\rm wide}}
=
\frac{B-W_{\rm narrow}}
     {B-W_{\rm wide}}
=
1+\frac{\Delta W}{\mathrm{KVcache}_{\rm wide}} .
\]
Here $B$ is the per-GPU memory available to weights and KV cache after
the fixed reserve, $W$ is the per-GPU resident weight footprint, and
$\Delta W=W_{\rm wide}-W_{\rm narrow}$.
The relation describes continuous memory capacity;
realizable full-length request counts are integer-valued.
Matching the KV-cache representation and sequence limit makes the
per-request state requirement cancel. The simple expression also holds
the non-weight reserve fixed.
A runtime-selected backend can change that reserve even
when the nominal serving settings are unchanged.

Admission is a capacity limit, not the instantaneous operator batch.
Request concurrency is offered work and admission is the maximum that
can reside.  Resident requests supply approximately one token row per
active sequence during decode, while prefill may process many prompt
tokens from each admitted request.  The closed form predicts the
resident-request admission ceiling; serving phase and scheduling determine the
matrix dimensions seen by an operator.

When a comparison's two sides are given different memory budgets or scheduler settings, the
difference between their reserves enters the numerator as $\Delta R$:
\[
\frac{\text{admits}_{\text{narrow}}}{\text{admits}_{\text{wide}}}
=1+\frac{\Delta W-\Delta R}{\text{KV cache}_{\text{wide}}}
\]
The reserve term $\Delta R$ accounts for memory consumed outside the weights
and KV cache that differs between the two deployments. When those reserves
differ, omitting them raises median error to 9.5\%; including them restores
0.25\%.

\begin{figure*}[tp]\centering
\includegraphics[width=0.9\textwidth]{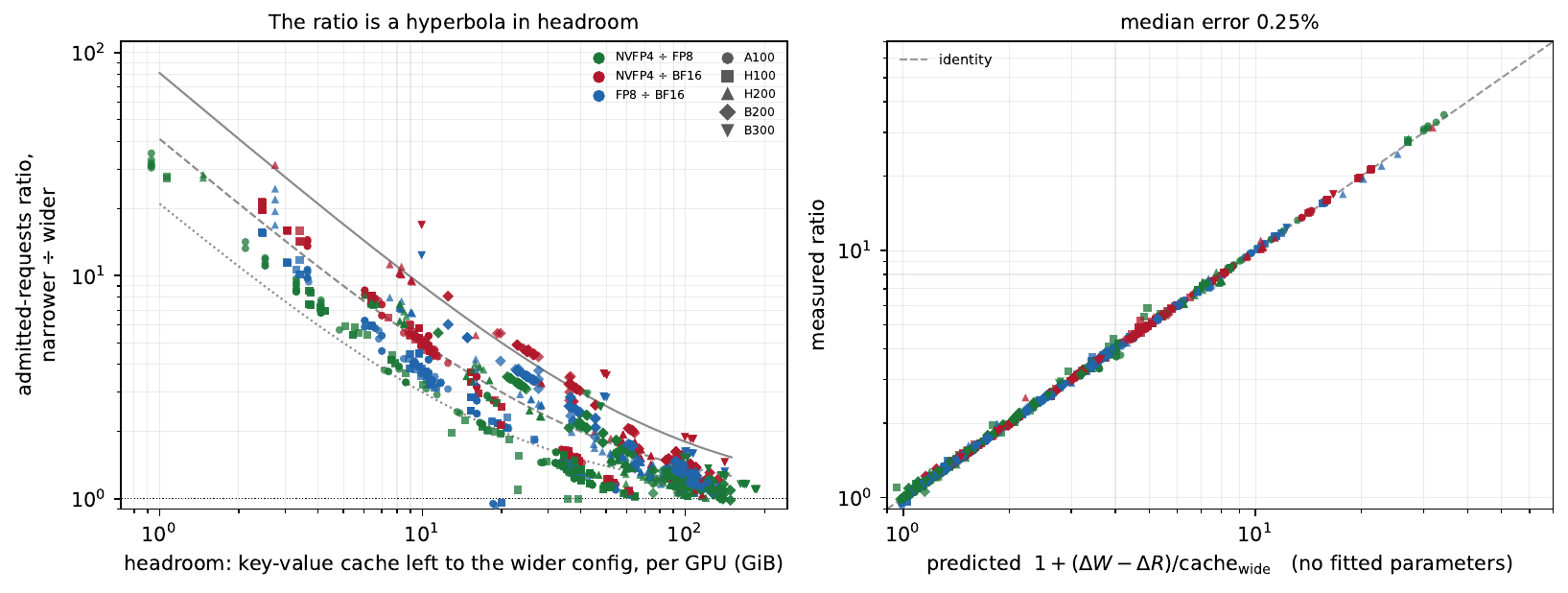}
\caption{The admission ratio is set by the wider configuration's remaining
KV-cache headroom, not by the datatype names.
\emph{Left:} measured admission ratio against the wider configuration's
remaining KV-cache capacity, with the family
$1+\Delta W/\mathrm{KVcache}_{\rm wide}$ shown at three values of
$\Delta W$.
\emph{Right:} measured ratios against the reserve-aware prediction
$1+(\Delta W-\Delta R)/\mathrm{KVcache}_{\rm wide}$.
The pairs compare stored representations with matching KV-cache
requirements; configured memory-budget differences enter through
$\Delta R$.  FP8--BF16 pairs provide a control in which neither checkpoint
is NVFP4.}
\label{fig:headroom}
\end{figure*}

The identity has
no term for datatype or encoding: it takes two resident weight footprints
and the wider configuration's KV-cache capacity, with no parameter fitted
to performance data.
Across the measured comparisons, the relation predicts
admission ratios to 0.25\% median error (Figure~\ref{fig:headroom}).
A fixed-datatype control changes only the kernel's resident footprint
and moves admission with it (Figure~\ref{fig:dose-kernel}).

The remaining residual includes deterministic operator padding and workspace
not represented in the closed form.

The capacity boundary also explains why ITL can become misleading under
overload.  In one Nemotron~3 Super/H200 sweep, offered load crosses the
engine-reported admission ceiling at 631 requests.  At the first point above
that ceiling, median TTFT rises from roughly half a second to several
seconds while ITL changes little; at still higher offered load, TTFT grows
by orders of magnitude while resident-workload throughput remains near its
plateau.  Additional load is waiting to enter the resident population rather
than enlarging the decode batch.  TTFT therefore exposes queueing that ITL,
by construction, does not.

The admission ratio follows a hyperbola in memory headroom: it is large when
the wider checkpoint leaves little KV-cache capacity and approaches 1 as
memory headroom grows.
The gain is set by how much KV-cache capacity the wider configuration
already has, not by the name of its format.  A larger card or higher rank
count leaves more headroom and therefore moves the same model down the
curve.  Nemotron~3 Ultra alone traces the same relation across the parts
and rank counts it ran.

Adding GPUs puts fewer weight bytes on each card, so the wider configuration has more KV cache left
and $\Delta W/\mathrm{KV\,cache}$ shrinks. The same bytes freed are worth less where there is already
room for them, so the advantage saturates as memory stops being scarce.

Every quantity required by the admission calculation is available before
workload benchmarking begins.  Once the resident checkpoint footprint---or
its estimate from model geometry and a specified representation
recipe---memory budget and reserve, and per-request KV-cache requirement
are known, the admission ratio can be computed without measuring serving throughput.  The relation has no architecture-specific fitted term.

Scheduling determines how admitted work is used, not how much fits in
memory.  Scheduler reservations that consume memory move the admission
boundary and enter the same memory accounting.

\subsection{Reducing weight size increases parallelism}\label{sec:dose}

\begin{table}[t]\centering\footnotesize
\begin{tabular}{@{}llrrr@{}}
\toprule
Model & Part & GPUs & Weights (GiB) & Full-length requests \\
\midrule
Llama3.3-70B & A100 & 1 & 67.7 $\rightarrow$ 39.9 & 2 $\rightarrow$ 81 \\
Llama3.3-70B & H100 & 1 & 67.7 $\rightarrow$ 40.0 & 3 $\rightarrow$ 82 \\
Nemotron 3 Super & H200 & 1 & 114.2 $\rightarrow$ 69.5 & 44 $\rightarrow$ 270 \\
Llama3.3-70B & H100 & 2 & 33.9 $\rightarrow$ 20.0 & 198 $\rightarrow$ 277 \\
Nemotron 3 Super & B200 & 8 & 16.9 $\rightarrow$ 10.4 & 4,559 $\rightarrow$ 4,780 \\
\bottomrule
\end{tabular}
\caption{The bytes freed by NVFP4 weights increase KV-cache
capacity, with the admission gain determined by the headroom
left by the FP8 checkpoint. Capacities are expressed as
whole full-length requests. (2,200-token sequence limit,
8-bit KV cache.)}
\label{tab:admission}
\end{table}

Near the memory-capacity boundary, a small change in available memory can
decide whether a deployment can serve even one full-length request.
Llama3.3-70B on one A100 is such a case.  With FP8 weights, a 90\% engine
budget leaves only 0.14~GiB for the KV cache, too little for one
request at the configured sequence limit.
Increasing the budget by a single percentage point adds
about 0.79~GiB, raising the available KV cache from
0.14 to 0.93~GiB and providing capacity for two
full-length requests.
The change is abrupt because the checkpoint is already sitting against the
capacity boundary, not because the extra memory is intrinsically large.

The NVFP4 checkpoint changes the scale of the same constraint.
Its resident weights occupy 39.94~GiB rather than
67.73~GiB, leaving enough memory at the original
90\% budget for 79 full-length requests.  No arithmetic has happened yet:
this difference exists before the first inference step.

Figure~\ref{fig:dose} isolates the mechanism three ways:
reduce the resident weights, reduce the bytes per KV-cache token, or change
the kernel-dependent resident footprint.  All three change request-equivalent capacity, and in all three
the throughput curve bends near the region identified by the
resulting admission limit.

Figure~\ref{fig:dose-width} changes the stored width. Hopper has no FP4 tensor cores, so the NVFP4
checkpoint's arithmetic runs at 16 bits. On H100 it runs 2.06\x{} the throughput at 256 requests,
because NVFP4 weights left 5.56\x{} the KV cache and the FP8 checkpoint stopped accepting work at
51 requests. The smaller checkpoint carries narrow weight data types and gets no native
narrow execution, and wins anyway on the memory it frees.

The kernel microbenchmark shows the opposite ranking at equal $M$
(Figure~\ref{fig:ratio}). For compute-intensive operators on H100,
native FP8 is faster than widened W4A16; at $M = 256$, W4A16 reaches
231~TFLOP/s while FP8 reaches 516~TFLOP/s. The serving deployment
nevertheless favors NVFP4. Its advantage therefore does not require
a faster equal-$M$ operator.

Changing the KV-cache element width acts on the other side of the same
accounting relation.  Halving the bytes per KV-cache token ideally doubles
request-equivalent capacity when no other limit intervenes.  The Figure~\ref{fig:dose-cache} configuration lands essentially on that byte-level
prediction, with a measured admission ratio of 2.00$\times$; block
allocation, scheduler limits, and fixed per-request state make the exact
ratio configuration-dependent elsewhere.

Figure~\ref{fig:dose-kernel} holds the checkpoint and stored datatype fixed
and changes the implementation.  The two kernels prepare different
persistent runtime weight representations, producing a 2.4~GiB difference
in resident weight allocation.  Their other runtime
reserves differ as well, leaving capacity for approximately 38 versus 73
request-equivalents.  Kernel selection can therefore change both the
execution curve and the memory left for the workload.

The other end of the load curve is a different mechanism. At one request in flight admission is
not the constraint, and \S\ref{sec:collects} discusses this operating point, where the freed memory goes to
context rather than to requests.

\section{Model Scaling and FP4 Deployment}
\label{sec:constraint}

Checkpoint footprint can reverse an
equal-$M$ operator ranking by changing the feasible resident workload.  Whether
that advantage survives model scaling depends on where model growth goes.

Across the published MoE population we study, growth is concentrated in
routed experts while the surrounding structures grow more slowly.  Narrow
representation therefore continues to cover the dominant source of parameter
growth as models scale.

\subsection{Parameter Composition under Model Scaling}
\label{sec:compression-scaling}

Sparse MoE architectures separate stored capacity from the expert computation
performed for each token: adding experts increases stored capacity while each
token still executes only its selected experts~\cite{clark2022,deepseekmoe,deepseekv2,deepseekv3}.  Other
scaling choices---larger experts or additional blocks---increase different
combinations of active computation, state, communication, and deployment
cost~\cite{glm5,ludziejewski2025}.  Routed capacity therefore has a distinct
capacity--compute tradeoff.  We examine whether published model geometries
follow this design strategy.

For the design-scaling analysis, we use 80 distinct NVFP4 MoE
publisher-repository model geometries spanning 3.33B to 2.78T logical
parameters. Each observation is the complete logical geometry of one model
traced through declared ancestry to a terminal repository in a
model-publishing namespace; repeated checkpoints with identical complete
model geometry count once.

Let $P$ denote total logical parameters, partitioned into
three architectural classes: $P_E$ contains routed experts;
$P_C$ contains compressible non-expert structures, including
shared experts, dense feed-forward layers, attention, and
state-space blocks; and $P_W$ contains wide structures,
including embeddings, output heads, routing, normalization,
and other residual structures. Thus, $P=P_E+P_C+P_W$.
These populations are defined by architectural role rather
than by the datatype assigned in any particular checkpoint.
Checkpoint precision allocation is analyzed separately
in \S3.2.

\begin{figure*}[t]\centering
\includegraphics[width=\textwidth]{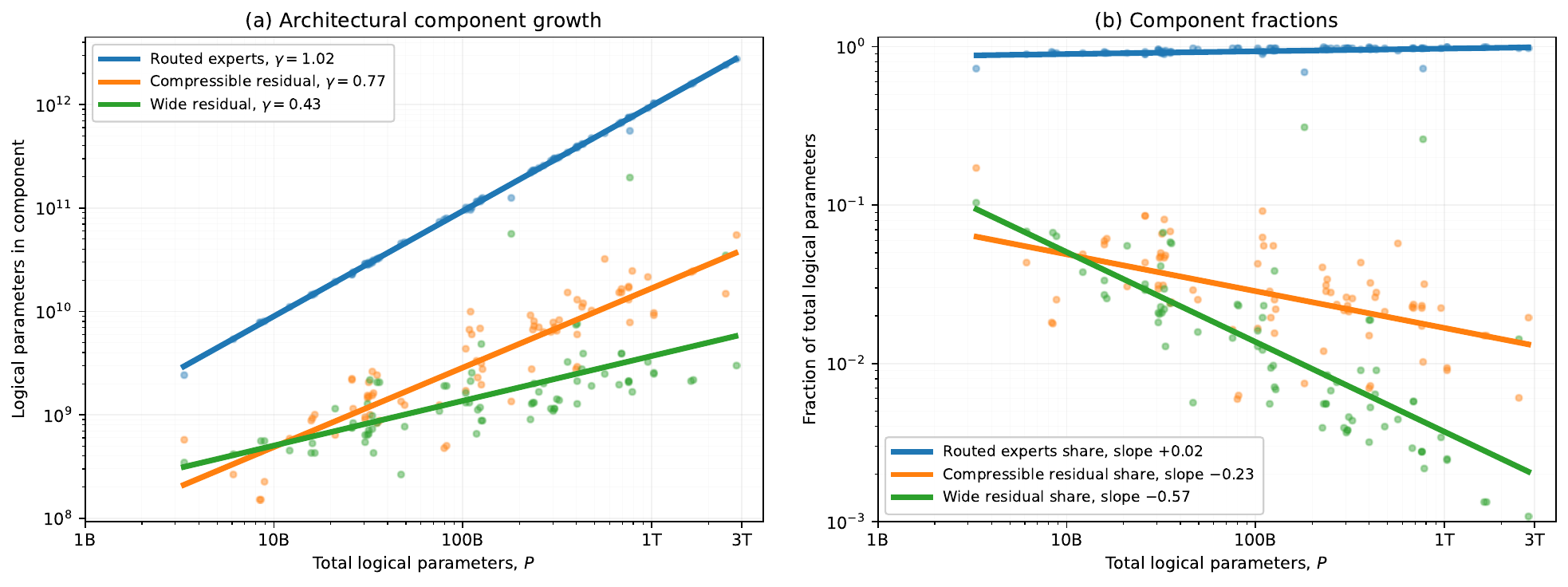}
\caption{\textbf{Parameter composition across publisher-repository MoE model
geometries; lines are log-log fits.} Each point is one distinct complete NVFP4 model geometry traced
to a terminal publisher repository. (a) Routed-expert capacity keeps pace
with total logical parameter growth, while the compressible and wide
architectural residuals grow sublinearly. (b) Routed experts increase slightly as a fraction of total model
capacity, while both residual fractions decline.}
\label{fig:architecture-scaling}
\end{figure*}

Across the publisher-repository geometries, we fit
$P_E\propto P^{1.02}$, $P_C\propto P^{0.77}$, and
$P_W\propto P^{0.43}$. Routed-expert capacity therefore
keeps pace with total model growth and increases slightly
as a share of the model, while both residual classes grow
sublinearly and occupy declining fractions of total capacity.
Figure~5 shows both component growth and changing composition.

The broader checkpoint ecosystem also contains derived geometries. Among
NVFP4 geometries classified as derived, most are reductions of their traced
base rather than larger extensions. Expert removal is the most common single
structural change and can reduce routed capacity while leaving the residual
structure nearly unchanged. These pruned and otherwise structurally modified models are characterized
separately from the design-scaling fit over the publisher-repository models.

Stored routed capacity grows through more expert-bearing layers, more experts
per layer, and larger individual experts: $P^{0.19}$, $P^{0.37}$, and
$P^{0.46}$, respectively. Across the publisher-repository model geometries, the selected
fraction $K/E$ tends to decrease with model size, where $K$ is the number of
selected experts and $E$ the number available per layer.

The wide-residual class occupies a declining fraction of total model capacity
as models scale.  Keeping selected structures at wider precision therefore
consumes a shrinking fraction of checkpoint capacity even when their assigned
precision does not change.

\subsection{Adaptive FP4 checkpoints}
\label{sec:format}

We exploit this changing parameter composition with adaptive mixed precision:
narrow representation is applied broadly where tolerated, while sensitive
structures retain wider precision~\cite{nemotron3ultra_nvfp4_modelopt_blog}.  We use \emph{FP4 checkpoints} for NVFP4
and its closely related predecessor MXFP4 collectively.  Both store E2M1
values with block scaling.  MXFP4 uses 32-value blocks with UE8M0 scales, for
approximately 4.25 bits per represented value.  NVFP4 stores a 4-bit E2M1
value, an E4M3 block scale for each 16 values, and one FP32 tensor scale,
i.e., $\approx 4.5$ bits per represented value.  NVFP4 is therefore
$3.56\times$ narrower than BF16 and $1.78\times$ narrower than FP8 before
tensor-level mixing, padding, and other checkpoint overheads.  Serving
experiments use NVFP4, and all serving-footprint results use measured resident
bytes rather than these nominal ratios.  The resource mechanisms studied here
depend on the resulting footprint rather than on which FP4 encoding produced
it.

\paragraph{Precision where it matters.}
Routed experts execute dense matrix operations after selection,
but routing makes discrete decisions: perturbing expert weights
changes the selected function, while perturbing a top-$K$
boundary can select a different expert. The router is therefore
a small shared structure whose decisions select among an
increasingly large expert population. Adaptive precision
retains width where needed and applies narrow representation
where tolerated.

One stored representation can use GPU-specific execution
paths.
Blackwell executes FP4 natively; earlier GPUs keep weights
packed and widen them only for execution, without a
persistent wide copy.

\subsection{Experimental Design and Measurement}
\label{sec:method}

Deployment comparisons ask what a checkpoint delivers; matched controls ask
why. Deployment comparisons use the framework's normal operator selection for
each checkpoint and GPU: the framework selects among available implementations
based on operator support and performance, as it would for normal serving. Deployment frontiers additionally allow each checkpoint its best
measured rank count and parallel layout. Matched controls instead change one
property while holding the remaining deployment settings fixed.

Matched pairs isolate individual effects: two deployments of the same model
differ in one property while GPU, rank count, sequence lengths, KV-cache
element, memory fraction, and scheduler settings remain fixed. The resulting difference therefore identifies the deployment
effect of the property under test.

The hardware provides an additional control. Within the same GPU generation,
H100/H200 and B200/B300 hold the GPU processor substantially constant while
changing the memory subsystem. The processor is nearly identical apart from
incremental improvements and fixes, while memory capacity and bandwidth
change. These pairs therefore vary memory resources while holding the GPU
itself effectively fixed.

We measure published checkpoints as running deployments, primarily with
vLLM~\cite{vllm}, with selected SGLang~\cite{sglang} and llama.cpp controls.
Operator implementations across the corpus come from
Marlin~\cite{marlin}, FlashInfer~\cite{flashinfer},
CUTLASS~\cite{cutlass}, TensorRT-LLM, and Triton; a deployment can draw
implementations from multiple libraries. The serving corpus spans five GPU
architectures.

Concurrency sweeps measure running servers under continuous batching rather
than isolated operator calls~\cite{orca}. We report throughput per GPU against
inter-token latency (ITL); unless otherwise noted, throughput is generated
output tokens per second for the whole instance, while deployment-frontier
views use total-token throughput. Generation length is controlled by the
workload, so compared runs use the same output-token numerator.

\section{Concentration, bandwidth demand, and execution}\label{sec:effects}

Section~\ref{sec:admission} measured the effect that dominates when memory
capacity limits concurrency: admission.  This section isolates the other three effects below both admission limits.
Both deployments can admit the offered work, so additional capacity
cannot enlarge their batches.

Concentration uses a smaller resident footprint to reduce the number of
GPUs required.  Bandwidth demand measures the cost of moving the stored
weights to the execution units.  Execution measures the arithmetic rate
once the operands reach those units, and is the only one of the three that
requires native narrow-datatype hardware.

\subsection{Concentration: bytes into whole GPUs}\label{sec:conc}

Admission spends the freed bytes on more requests; concentration spends them on fewer GPUs.
Weights divided by per-GPU capacity, rounded up, gives the fewest ranks that can hold the model. A
deployment can be given more, for latency or for topology, and never fewer. Narrowing the stored width
shrinks the bytes continuously, but that minimum drops only when the bytes cross a capacity boundary:
the GPU count falls as a staircase, to an observed maximum of 4\x{} fewer GPUs from BF16 to NVFP4, until the model fits on one card.
The usable per-GPU capacity is the card capacity minus the runtime reserve.
That reserve includes collective buffers, captured graphs, activation
workspace, and per-slot state; its size depends on the model and serving
configuration rather than scaling directly with card capacity.

Adding ranks increases aggregate compute and memory capacity, increasing
per-configuration throughput, but it does not preserve per-GPU efficiency.
Concentration moves in the opposite direction.  Across pure tensor-parallel,
within-node comparisons,
a rank doubling retains a median 63\% of per-GPU throughput for routed-MoE
models and 78\% for dense models, corresponding to
26\% and 56\% median gains in total throughput.  Routed MoE already reduces
per-token compute through expert selection, so additional ranks return less
throughput than they do for dense models, making the concentration enabled by
smaller checkpoints particularly valuable for routed MoE.

\subsection{Bandwidth demand: fewer bytes to move}\label{sec:bw}

\begin{figure*}[t]\centering
\includegraphics[width=\textwidth]{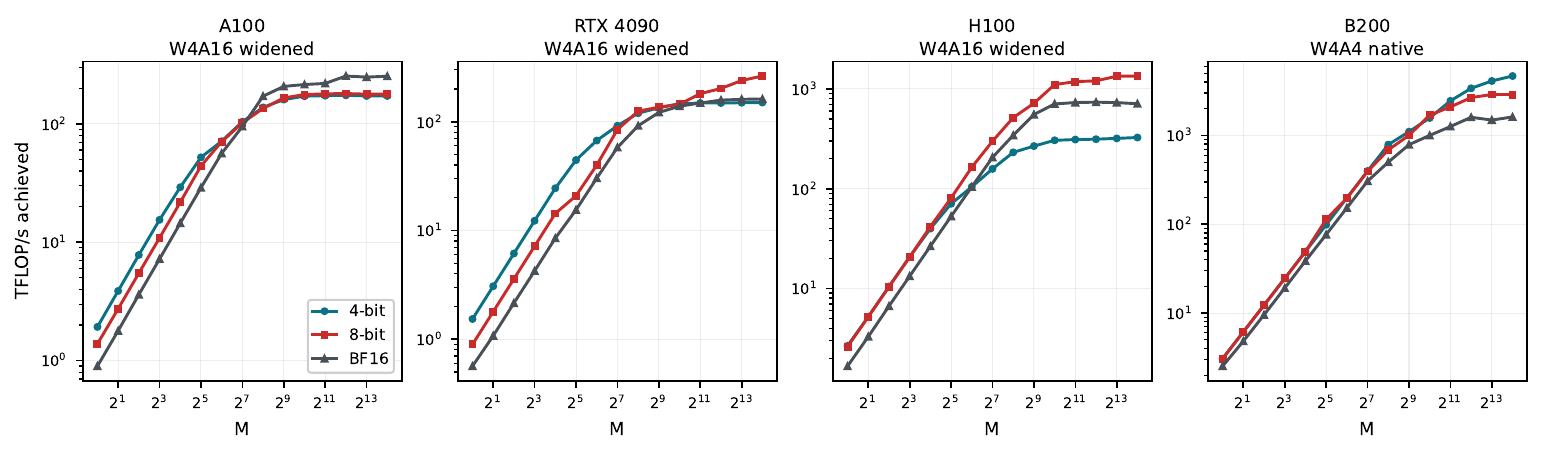}
\caption{\textbf{GEMM roofline microbenchmark.} One linear layer's GEMM at
$N=5{,}376$ by $K=4{,}096$, with $M$ swept from 1 to 16,384. Narrower stored
weights reduce memory traffic; native narrow arithmetic additionally raises
the compute ceiling.}
\label{fig:ratio}
\end{figure*}

At small decode batches, the dominant GEMM memory stream is the weight
matrix: the same weights are fetched to generate only a few token rows.
For $C_{M\times N}=A_{M\times K}B_{K\times N}$,
the GEMM performs approximately $2MKN$ operations.  If the dominant memory
traffic is one read of the $K\times N$ weight matrix at $b$ stored bytes per
weight, its \emph{weight-stream arithmetic intensity} is
\[
I_{\rm weight}\simeq \frac{2MKN}{bKN}=\frac{2M}{b}
\quad\text{FLOP/byte}.
\]
Activation and output traffic add $O(MK+MN)$ bytes, so this approximation
is most accurate at small $M$ for the large weight matrices considered
here.  Increasing batch size amortizes the weight read until arithmetic
rather than weight bandwidth becomes the limiting resource~\cite{roofline}.
Figure~\ref{fig:ratio} measures
one GEMM shape from the bandwidth-bound branch to the
compute ceiling.

Reducing weight traffic matters most where memory bandwidth is scarce.
For the Figure~\ref{fig:ratio} GEMM at $M=1$, reading NVFP4 weights through
the W4A16 widening path reaches 1.6$\times$ the BF16 rate on H100 and
2.7$\times$ on RTX~4090.  As $M$ grows, the operators approach their execution
ceilings.  On H100,
native FP8 then pulls well above widened W4A16.  The low-$M$ advantage
therefore comes from moving fewer stored weight bytes, not from faster FP4
arithmetic.

H100 and H200 provide a hardware-supply control without changing the GPU
generation's arithmetic paths.  H200 increases both memory bandwidth and
memory capacity; to remove capacity as an admission confound, we compare only
matched configurations below their measured admission ceilings on both parts.

Increasing memory feed rate benefits decode broadly and can also benefit
prompt processing when the prompt workload presents sufficient memory demand.
Across these matched H100/H200 configurations, H200 improves median ITL by
about 12\% and total throughput by about 10\%; prompt-heavy 8k/1k TTFT
improves by about 11\%, while balanced and decode-heavy TTFT change much less.

Routed experts separate the capacity and bandwidth effects of stored width.
Every stored expert contributes to resident footprint, but only the experts
selected for a token contribute expert-weight traffic for that token.  Narrow
representation therefore acts on the full routed-expert population for
capacity while its per-token bandwidth effect follows the selected experts.

\subsection{Execution: the arithmetic path}\label{sec:exec}

Arithmetic width and persistent runtime footprint are separate properties of
an implementation.  A backend may repack or pad checkpoint weights at load
time, while execution may consume that representation natively or widen
operands transiently.  In matched comparisons that hold the backend fixed,
W4A16 and W4A4 have essentially identical resident weight footprints, as do
W8A16 and W8A8; admission is correspondingly unchanged.  Backend selection,
rather than arithmetic width itself, can change resident memory.

Figure~\ref{fig:ratio} shows the arithmetic consequence of the same
transition: once the operator leaves the bandwidth-bound branch, its execution
path determines the compute ceiling.

Figure~\ref{fig:dose-kernel} provides the complementary implementation
control.  The checkpoint and stored datatype are identical, yet the two
backends differ in persistent resident weight memory and other runtime
reserves.  Kernel selection can therefore move both the execution curve and
the admission limit at which that curve is sampled.

\begin{table}[t]\centering\scriptsize
\begin{tabular}{@{}llrrrrr@{}}
\toprule
& & \multicolumn{4}{c}{Request concurrency} & \\
\cmidrule(lr){3-6}
Part & in / out & 1 & 8--16 & 128--256 & 512$+$ & models \\
\midrule
\multicolumn{7}{@{}l}{W8A8 against W8A16, Hopper and Blackwell} \\
H100 & 1k / 1k & 1.05\x & 1.05\x & 1.12\x & 1.33\x & 6 \\
H100 & 1k / 8k & 1.09\x & 1.08\x & 1.14\x & 1.17\x & 5 \\
H100 & 8k / 1k & 1.11\x & 1.22\x & 1.53\x & 1.65\x & 5 \\
H200 & 1k / 1k & 1.04\x & 1.08\x & 1.28\x & 1.46\x & 4 \\
H200 & 1k / 8k & 1.07\x & 1.09\x & 1.23\x & 1.30\x & 4 \\
H200 & 8k / 1k & 1.11\x & 1.40\x & 1.50\x & 1.53\x & 5 \\
B200 & 1k / 1k & 1.23\x & 1.22\x & 1.26\x & 1.48\x & 7 \\
B200 & 1k / 8k & 1.29\x & 1.24\x & 1.44\x & 1.37\x & 7 \\
B200 & 8k / 1k & 1.25\x & 1.34\x & 1.62\x & 1.71\x & 7 \\
B300 & 1k / 1k & 1.25\x & 1.30\x & 1.40\x & 1.22\x & 4 \\
B300 & 1k / 8k & 1.31\x & 1.30\x & 1.60\x & 1.60\x & 3 \\
B300 & 8k / 1k & 1.31\x & 1.38\x & 1.86\x & 2.16\x & 2 \\
\addlinespace[2pt]
\multicolumn{7}{@{}l}{W4A4 against W4A16, Blackwell} \\
B200 & 1k / 1k & 1.27\x & 1.27\x & 1.36\x & 1.50\x & 8 \\
B200 & 1k / 8k & 1.30\x & 1.30\x & 1.52\x & 1.45\x & 8 \\
B200 & 8k / 1k & 1.30\x & 1.41\x & 1.65\x & 1.70\x & 8 \\
B300 & 1k / 1k & 1.25\x & 1.32\x & 1.43\x & 1.35\x & 4 \\
B300 & 1k / 8k & 1.32\x & 1.34\x & 1.60\x & 1.54\x & 3 \\
B300 & 8k / 1k & 1.35\x & 1.45\x & 1.85\x & 2.06\x & 3 \\
\bottomrule
\end{tabular}
\caption{\textbf{Native tensor core speedup factor.} Throughput on each part's native tensor core divided by
throughput on the widening path, by request length and concurrency. Each cell reports the median
throughput ratio across matched configurations within the indicated concurrency band. The final column
gives the number of distinct models contributing to each row.}
\label{tab:datapath-load}
\end{table}

Operator batches come from scheduled token work: resident decode
sequences and prompt-token chunks, subject to the scheduler's
batched-token limit. Under tensor parallelism, splitting the model reduces the matrix extent
assigned to each rank while leaving the token dimension $M$ unchanged.
On one B200, the same Llama3.3-70B checkpoint has median
native-to-widened throughput ratios of 2.10\x{} on the decode-heavy
workload and 4.50\x{} on the prefill-heavy workload across matched
comparisons at $C \geq 32$.

Table~\ref{tab:datapath-load} isolates execution width by comparing
matched configurations that differ in the tensor-core path used for the
same stored width.  Hopper executes FP8 natively but widens FP4; Blackwell
adds native FP4 execution while retaining its FP8 path.  The table therefore
contains separate comparisons for the two stored widths.

The gain from native narrow arithmetic depends on the matrix shapes the
serving phase presents.  Decode typically supplies small token-row batches,
where stored-weight traffic remains important; prompt-heavy prefill presents
larger token-row batches and more often makes compute throughput limiting.
Native narrow execution matters most once compute throughput itself limits
performance. 

\subsection{Composing the effects}\label{sec:compose}

\begin{figure*}[t]\centering
\begin{subfigure}[t]{0.63\textwidth}\centering
\vspace{0pt}
\begingroup
\setlength{\tabcolsep}{2.5pt}
\renewcommand{\arraystretch}{1.08}
\scriptsize
\begin{tabular}{r|rr|rr|rr|rr|rr|rrr}
\toprule
 & \multicolumn{2}{c|}{Queuing}
 & \multicolumn{2}{c|}{Prefill}
 & \multicolumn{2}{c|}{TTFT}
 & \multicolumn{2}{c|}{Observed}
 & \multicolumn{2}{c|}{Decode-only}
 & \multicolumn{3}{c}{Output tok/s} \\
 C
 & \multicolumn{2}{c|}{(s)}
 & \multicolumn{2}{c|}{(s)}
 & \multicolumn{2}{c|}{(s)}
 & \multicolumn{2}{c|}{ITL (ms)}
 & \multicolumn{2}{c|}{ITL (ms)}
 & \multicolumn{3}{c}{} \\
\cmidrule(lr){2-3}
\cmidrule(lr){4-5}
\cmidrule(lr){6-7}
\cmidrule(lr){8-9}
\cmidrule(lr){10-11}
\cmidrule(lr){12-14}
 & FP8 & NVFP4
 & FP8 & NVFP4
 & FP8 & NVFP4
 & FP8 & NVFP4
 & FP8 & NVFP4
 & FP8 & NVFP4 & Ratio \\
\midrule
1    & 0.01 & 0.01 & 0.16 & 0.16 & 0.17 & 0.17 & 6.6 & 5.9 & 6.4 & 5.8 & 149 & 164 & 1.10$\times$ \\
8    & 0.05 & 0.07 & 0.15 & 0.16 & 0.20 & 0.23 & 8.4 & 8.1 & 7.4 & 7.1 & 870 & 904 & 1.04$\times$ \\
32   & 0.20 & 0.20 & 0.18 & 0.18 & 0.38 & 0.37 & 13.8 & 13.7 & 10.3 & 9.9 & 2,154 & 2,189 & 1.02$\times$ \\
128  & 0.71 & 0.66 & 0.18 & 0.18 & 0.90 & 0.84 & 28.1 & 24.9 & 17.2 & 14.4 & 4,280 & 4,807 & 1.12$\times$ \\
205  & 1.11 & 1.00 & 0.19 & 0.18 & 1.30 & 1.17 & 41.2 & 33.9 & 27.2 & 20.3 & 4,691 & 5,667 & 1.21$\times$ \\
256  & 9.97 & 1.27 & 0.18 & 0.18 & 10.14 & 1.46 & 44.8 & 35.6 & 27.0 & 20.1 & 4,260 & 6,680 & 1.57$\times$ \\
512  & 57.63 & 2.59 & 0.15 & 0.20 & 57.79 & 2.80 & 47.4 & 54.5 & 26.4 & 27.8 & 4,151 & 8,662 & 2.09$\times$ \\
646  & 85.31 & 6.05 & 0.15 & 0.23 & 85.46 & 6.28 & 48.4 & 64.9 & 27.0 & 33.7 & 4,030 & 8,845 & 2.19$\times$ \\
1k   & 153.84 & 41.23 & 0.14 & 0.17 & 153.98 & 41.40 & 49.3 & 79.2 & 27.0 & 33.0 & 4,008 & 7,690 & 1.92$\times$ \\
\bottomrule
\end{tabular}
\endgroup
\captionsetup{width=316.14pt}
\caption{Mean TTFT is decomposed into prompt-processing time and
queuing, including scheduling and delivery overhead. Observed ITL is compared with the
generated-token-weighted mean duration of decode-only engine iterations.}
\label{tab:admission-latency}
\end{subfigure}\hfill
\begin{subfigure}[t]{0.36\textwidth}\centering
\vspace{-3.2pt}
\includegraphics[width=\linewidth]{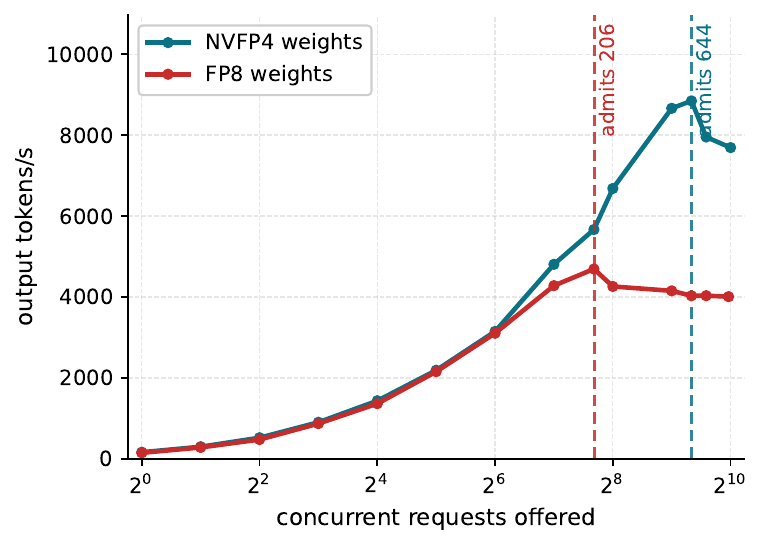}
\captionsetup{skip=1pt}
\caption{Output-token throughput versus offered concurrency.
Dashed rules mark the reported resident-request admission limits.}
\label{fig:admission-throughput}
\end{subfigure}
\caption{Nemotron 3 Ultra on four B200s, 1k/1k.
Rank count, KV-cache precision, and memory fraction are
identical for both formats.}
\end{figure*}

The effects compose because each changes either the operating point a
deployment can reach or the performance available at that point.  A smaller
resident footprint can admit more work or concentrate the model onto fewer
GPUs; the resulting workload and per-rank problem determine the operator
shapes at which bandwidth demand and execution are realized.  Representation
can therefore change several resources at once, and the value of any one
change depends on what the others make feasible.

Implementation choice creates a feedback path through the same system.  The
fixed-checkpoint control in Figure~\ref{fig:dose-kernel} changes both execution
performance and resident memory, so the two implementations are evaluated at
different feasible operating points.  Neither equal-$M$ kernel speed nor
resident footprint alone determines the serving winner: what matters is the
throughput each implementation delivers at the operating point its own
footprint permits.

Additional resident memory can buy execution rate; reducing resident memory
buys admission or concentration at the cost of operator speed.  Which wins is
determined by the complete serving configuration, not by a datatype,
footprint, or kernel ranking in isolation.

Figure~\ref{tab:admission-latency} and
Figure~\ref{fig:admission-throughput} put these effects
together for Nemotron 3 Ultra on four B200s. The formats track closely at low concurrency.
Once FP8 reaches its roughly 200-request admission boundary,
additional requests queue, while NVFP4 continues growing
its resident population. At 512 offered requests, NVFP4
delivers 2.09$\times$ the output throughput, while FP8's
time to first token is 20.7$\times$ longer.

The TTFT decomposition identifies the source of this
difference. At C512, waiting and overhead account for
57.6~s with FP8 versus 2.6~s with NVFP4, while prompt
processing takes only 0.16--0.21~s. The smaller checkpoint
therefore postpones admission-induced queueing rather than
accelerating prompt processing.

Mixed prefill/decode execution increases inter-token latency:
decode tokens share iterations with much larger prefill chunks.
At C512, NVFP4's observed ITL is 54.5~ms, versus 27.8~ms
for decode-only iterations. The gap grows further at higher
concurrency.

NVIDIA Dynamo supports disaggregated serving, separating
prefill and decode onto different workers to avoid
mixed-batch interference~\cite{mitra2026disaggregation}.

Figure~1 shows the complementary throughput-per-GPU
versus per-user generation-rate tradeoff.

\section{The anti-scaling boundary}\label{sec:antiscaling}

The benefits above depend on which resource limits performance. We call their
common boundary the \emph{anti-scaling law}: narrowing helps through the
resources it relieves, and each gain fades once that resource no longer
constrains performance. The admission ratio approaches 1 as the wider
checkpoint gains KV-cache headroom,

\[
1 + \Delta W/\mathrm{KVcache}_{\rm wide} \longrightarrow 1.
\]

Concentration ends once the model fits on one GPU; bandwidth relief stops
paying once weight traffic no longer limits the operator; and native narrow
arithmetic stops paying once compute throughput no longer limits performance.

A narrower checkpoint therefore has no single speedup factor. Which benefit
remains depends on which resource still constrains performance. On hardware
that widens the stored representation, conversion can make the narrow
checkpoint slower when compute dominates; where native narrow arithmetic is
available, it raises throughput only while compute is the limiting resource.

A fixed-rank comparison illustrates this boundary. With
Llama3.3-70B on two H100s, memory capacity no longer limits the
measured load, so reducing checkpoint footprint cannot increase resident work.
Rank count is held fixed, and the dense GEMM is compute-bound: H100 must
widen NVFP4 before multiplication, whereas FP8 executes natively.

On B200 the resource balance changes.  The same model remains
compute-bound, but Blackwell executes FP4 natively at the higher narrow
arithmetic rate.  The condition that penalizes NVFP4 on H100 therefore
favors it on B200.

Reducing H100 to one rank makes memory scarce again: the FP8 checkpoint fills seven-eighths of the card
and what is left holds one or two requests, while the NVFP4 checkpoint fills under half and reaches 41
request-equivalents with a 16-bit KV cache at the 2,200-token limit. A batch of one or two leaves the FP8
checkpoint's multiply waiting on memory, where the faster FP8 tensor core buys nothing.
The narrower checkpoint's admission advantage falls at every rank doubling in all 78 cases where
configurations differ only in rank count.

Nemotron 3 Nano 30B-A3B traces this transition from A100 through
H100 and H200 to B200.  On A100 and H100, one-rank BF16 encounters
its capacity boundary as concurrency increases; for some workloads,
distributing BF16 across two GPUs improves throughput per GPU.
Widened NVFP4 delivers 2.0--5.0\x{} the BF16 throughput per GPU
on these GPUs.  On H200, both representations have sufficient
capacity at one rank for the measured loads, and the
NVFP4-to-BF16 ratio contracts to 0.76--1.10\x{}.  B200 retains
that capacity headroom but adds native W4A4 execution, where
NVFP4 reaches 1.21--1.56\x{} the BF16 throughput per GPU.

The dependence on capacity persists at larger model scales:
when capacity remains scarce, gains from the smaller resident
footprint remain valuable even on newer GPUs.  The boundary
therefore follows resource headroom rather than GPU generation.
Those capacity-driven gains contract as the system acquires headroom; native
narrow execution likewise helps only while compute limits performance.

\section{Single-user local inference}\label{sec:collects}\label{sec:single}

The same checkpoint serves different resources at the two endpoints of load.
On a loaded server, memory freed by a smaller checkpoint admits additional
resident requests; with one request in flight, the same memory instead extends
context capacity.  Admission therefore changes concurrency under load but
becomes context capacity at one request, where concentration, bandwidth
demand, and execution determine the delivered rate.  The same representation
can therefore benefit both endpoints for different reasons.

A consumer card carries a fraction of a datacenter part's memory, so the
stored representation determines both which models fit and how much memory
remains for one sequence.  Fixing the admitted count at one turns the
admission accounting into a context-capacity calculation: $L_{\max}$ is the
largest context whose sequence state fits in the memory remaining after
weights and reserves.

For a full-attention model, sequence-state memory grows approximately
linearly with context length.  Hybrid architectures additionally carry
bounded sliding-window or recurrent state, so a single bytes-per-token
approximation does not describe their context scaling exactly.  Table~\ref{tab:context} applies this memory accounting to the measured
one-GPU configurations, reporting which checkpoints fit and the resulting
memory-limited context-capacity ceiling.

\begin{table}[t]\centering\scriptsize\setlength{\tabcolsep}{3pt}
\begin{tabular}{@{}lllrr@{}}
\toprule
 & & & \multicolumn{2}{c}{Context capacity ($10^3$ tokens)} \\
\cmidrule(lr){4-5}
Model & Part & KV cache & FP8 ckpt & NVFP4 ckpt \\
\midrule
Nemotron 3 Nano 4B & Titan RTX & fp16 & 890 & 1,180 \\
 & RTX 3090 & bf16 & 1,050 & 1,120 \\
 & RTX 3090 Ti & bf16 & 1,050 & 1,120 \\
 & RTX 4090 & fp8 & 2,200 & 2,340 \\
 & A100 & bf16 & 4,550 & 4,670 \\
 & H100 & fp8 & 9,050 & 9,150 \\
 & H200 & fp8 & 16,700 & 16,800 \\
 & B200 & fp8 & 21,500 & 21,700 \\
 & B200 & nvfp4 & 37,700 & 38,100 \\
\addlinespace[2pt]
Nemotron 3 Nano 30B & Titan RTX & fp16 & --- & 188 \\
 & RTX 3090 & bf16 & --- & 572 \\
 & RTX 3090 Ti & bf16 & --- & 569 \\
 & RTX 4090 & fp8 & --- & 1,190 \\
 & A100 & bf16 & 7,670 & 9,810 \\
 & H100 & fp8 & 14,900 & 19,300 \\
 & H200 & fp8 & 35,100 & 39,500 \\
 & B200 & fp8 & 47,700 & 52,100 \\
 & B200 & nvfp4 & 83,500 & 91,100 \\
\addlinespace[2pt]
Gemma4-26B & Titan RTX & fp16 & --- & 79.5 \\
 & RTX 3090 & bf16 & --- & 85.3 \\
 & RTX 3090 Ti & bf16 & --- & 85.0 \\
 & RTX 4090 & fp8 & --- & 298 \\
 & A100 & bf16 & 2,210 & 2,560 \\
 & H100 & fp8 & 4,400 & 5,090 \\
 & H200 & fp8 & 9,650 & 10,300 \\
 & B200 & fp8 & 13,000 & 13,700 \\
 & B200 & nvfp4 & \multicolumn{2}{c}{\textit{no attention kernel}} \\
\addlinespace[2pt]
Gemma4-31B & 24 GB cards & & \multicolumn{2}{c}{\textit{out of memory}} \\
 & A100 & bf16 & 342 & 344 \\
 & H100 & fp8 & 681 & 684 \\
 & H200 & fp8 & 2,280 & 2,290 \\
 & B200 & fp8 & 3,110 & 3,120 \\
 & B200 & nvfp4 & \multicolumn{2}{c}{\textit{no attention kernel}} \\
\addlinespace[2pt]
Qwen3.6-35B & 24 GB cards & & \multicolumn{2}{c}{\textit{out of memory}} \\
 & A100 & bf16 & 1,970 & 2,720 \\
 & H100 & fp8 & 4,170 & 5,620 \\
 & H200 & fp8 & 10,300 & 11,700 \\
 & B200 & fp8 & 14,200 & 15,600 \\
 & B200 & nvfp4 & 24,900 & 27,500 \\
\addlinespace[2pt]
Nemotron 3 Super & 24 GB cards & & \multicolumn{2}{c}{\textit{out of memory}} \\
 & A100 & bf16 & --- & 374 \\
 & H100 & fp8 & --- & 489 \\
 & H200 & fp8 & 4,500 & 15,300 \\
 & B200 & fp8 & 13,700 & 25,000 \\
 & B200 & nvfp4 & 23,600 & 43,200 \\
\bottomrule
\end{tabular}
\caption{Memory-limited context capacity for one request on one GPU,
reported in thousands of tokens. Values are resource ceilings rounded
to three significant digits.}
\label{tab:context}
\end{table}

The KV cache element follows the part: FP8 from Ada on, 16-bit before it, where one resident
sequence would pay for an FP8 copy and its 16-bit conversion at every step; under load the balance
turns, and an A100 with many resident sequences gains from the FP8 element (\S\ref{sec:admission}).
NVFP4 as a KV cache element gets a second B200 row. On the 24~GB cards only Nano 4B loads in FP8.  For this model the measured
resident-footprint difference between FP8 and NVFP4 is modest, so the
additional context capacity is correspondingly modest. One user also sees up to 2.4\x{} the tokens per
second against BF16 on one GPU. At one request, decode time is dominated by fetching the
weight matrix, and a narrower checkpoint fetches fewer bytes.

The B200 rows also apply NVFP4 to sequence state where an attention
kernel is available.  This acts on the per-request-state term rather
than the resident-weight term, so narrower weights and narrower KV state
can compound within the same memory budget.

\section{Related work}
\label{sec:related}

\paragraph{Quantization and low-precision execution.}
Post-training and activation-aware quantization methods including
GPTQ~\cite{gptq}, AWQ~\cite{awq}, and SmoothQuant~\cite{smoothquant}
reduce model precision while preserving quality.
Atom~\cite{atom} demonstrates throughput gains from low-bit quantization
and larger feasible batches under latency constraints.
Here we quantify admission boundaries and their effects
on deployment rankings across execution paths and GPU
generations.  VS-Quant~\cite{vsquant}
and microscaling formats~\cite{microexponents} develop fine-grained scaling
representations, while NVIDIA's NVFP4 work~\cite{nvfp4,nvfp4blog}
describes the NVFP4 format and quantization methods.
Any-Precision~\cite{anyprecision}, Ladder~\cite{ladder}, and
related systems study efficient execution across multiple precisions and
hardware capabilities; Schr\"odinger's FP~\cite{schrodinger} studies
dynamic floating-point containers in training.

\paragraph{Sparse and mixture-of-experts models.}
Mixture-of-experts work develops sparse architectures in which routed
capacity can grow separately from the active computation of each
token~\cite{deepseekmoe,deepseekv2,deepseekv3}.  Studies of MoE scaling
examine expert granularity, active and total parameters, training compute,
memory, inference efficiency, routing, and downstream
quality~\cite{clark2022,abnar2025,zhao2025,finegrained2024,yun2024inference,ludziejewski2025,nakamura2026}.

\paragraph{LLM serving and memory management.}
Modern serving systems improve throughput and latency through continuous
batching, memory management, scheduling, parallelism, and disaggregated
execution.  PagedAttention and vLLM~\cite{vllm} provide the paged KV-cache
management and continuous-batching foundation used by our serving
experiments.  vAttention~\cite{vattention}, AlpaServe~\cite{alpaserve},
and related work study memory capacity and serving efficiency.
DistServe~\cite{distserve}, Sarathi-Serve~\cite{sarathiserve},
Helix~\cite{helix}, and related serving systems study latency objectives,
scheduling, placement, parallelism, and heterogeneous
deployment~\cite{scaling,qlm,daiqueue}.  Classical queueing and overload
control provide foundations for reasoning about waiting and
overload~\cite{kingman1961,welsh2003}.

\paragraph{GPU execution systems.}
GPU libraries and inference systems provide the kernels and runtime
mechanisms through which datatype and model choices execute.
CUTLASS~\cite{cutlass}, FlashInfer~\cite{flashinfer},
Marlin~\cite{marlin}, FlashAttention,
Triton, and Tutel~\cite{tutel} provide optimized kernels, compilers,
and runtimes for dense, quantized, attention, and mixture-of-experts
workloads.  Marlin~\cite{marlin} accelerates batched inference by loading compressed
weights and dequantizing them for 16-bit arithmetic. QServe~\cite{qserve} develops W4A8KV4 serving.
LiquidGEMM~\cite{liquidgemm} attributes W4A8 serving gains
over W8A8 to larger batches enabled by smaller weights,
and gains over W4A16 to higher arithmetic throughput.

Our study connects these lines of work at deployment time: stored
representation, model architecture, memory admission, serving
configuration, and the implementations available on successive GPU
generations jointly determine the operating point that a deployed
checkpoint can reach.

\section{Conclusion}\label{sec:conclusion}

Atom~\cite{atom} and LiquidGEMM~\cite{liquidgemm} demonstrate
serving gains from larger batches enabled by memory savings.
Our analysis connects admission, concentration, bandwidth demand,
and execution to explain deployment rankings across model sizes,
workloads, GPU counts, and hardware generations. Checkpoint
footprint changes the feasible workload and per-GPU operator
shapes; weight traffic and arithmetic support determine
performance at those shapes. On H100, the smaller NVFP4
checkpoint leaves more memory for request state, admits more
concurrent work, and supplies larger operator batches.
The resulting throughput gain outweighs W4A16's slower
arithmetic at equal compute-intensive operator shapes,
reversing the deployment ranking. This is admission
before arithmetic.

The admission boundary follows directly from resident memory accounting.  At
equal reserves its ratio is $1+\Delta W/\mathrm{KVcache}_{\rm wide}$,
and the reserve-aware form matches the measurements without a fitted
performance parameter.  The same accounting explains both large gains near a
memory boundary and negligible gains where the wider checkpoint already has
headroom.

The observed MoE scaling trends continue through frontier model
sizes: growth remains concentrated in routed experts, expanding
stored capacity while limiting active computation. This strategy
also favors adaptive compression. FP4 compresses the growing
expert population, while structures retained at wider precision,
such as routers, embeddings, and output heads, consume a shrinking
fraction of the checkpoint.

Each weight-width-driven benefit lasts only while the resource it relieves
constrains performance. The admission advantage disappears as memory gains
headroom, concentration ends when the model fits on one GPU, bandwidth relief
ends when weight traffic ceases to limit performance, and native narrow
arithmetic stops paying when compute throughput ceases to limit performance.
Older hardware can therefore benefit from a narrow stored checkpoint without
executing that datatype natively, while newer hardware can add native narrow
execution where compute is scarce. Stored representation determines the
resources available before execution; the runtime's arithmetic path determines
how that workload executes.

\begingroup
\small
\raggedright
\widowpenalty=0 \clubpenalty=0 \interlinepenalty=0 \brokenpenalty=0
\setlength{\emergencystretch}{3em}
\let\oldthebibliography\thebibliography
\renewcommand{\thebibliography}[1]{\oldthebibliography{#1}\setlength{\itemsep}{0pt plus 0.3pt}\setlength{\parsep}{0pt}\setlength{\topsep}{2pt}}

\endgroup


\begin{thebibliography}{10}

\bibitem{abnar2025}
Samira Abnar, Harshay Shah, Dan Busbridge, Alaaeldin El-Nouby, Joshua~M.
  Susskind, and Vimal Thilak.
\newblock Parameters vs {FLOPs}: Scaling laws for optimal sparsity for
  mixture-of-experts language models.
\newblock In {\em {ICML}}, pages 204--230, 2025.
\newblock arXiv:2501.12370.

\bibitem{sarathiserve}
Amey Agrawal, Nitin Kedia, Ashish Panwar, Jayashree Mohan, Nipun Kwatra,
  Bhargav~S. Gulavani, Alexey Tumanov, and Ramachandran Ramjee.
\newblock Taming throughput-latency tradeoff in {LLM} inference with
  {Sarathi-Serve}.
\newblock In {\em {OSDI}}, pages 117--134, 2024.

\bibitem{gqa}
Joshua Ainslie, James Lee-Thorp, Michiel de~Jong, Yury Zemlyanskiy, Federico
  Lebr{\'o}n, and Sumit Sanghai.
\newblock {GQA}: Training generalized multi-query transformer models from
  multi-head checkpoints.
\newblock In {\em {EMNLP}}, pages 4895--4901, 2023.

\bibitem{clark2022}
Aidan Clark, Diego De~Las~Casas, Aurelia Guy, Arthur Mensch, Michela Paganini,
  Jordan Hoffmann, Bogdan Damoc, Blake Hechtman, Trevor Cai, Sebastian
  Borgeaud, George~Bm Van Den~Driessche, Eliza Rutherford, Tom Hennigan,
  Matthew~J Johnson, Albin Cassirer, Chris Jones, Elena Buchatskaya, David
  Budden, Laurent Sifre, Simon Osindero, Oriol Vinyals, Marc'Aurelio Ranzato,
  Jack Rae, Erich Elsen, Koray Kavukcuoglu, and Karen Simonyan.
\newblock Unified scaling laws for routed language models.
\newblock In {\em {ICML}}, pages 4057--4086, 2022.

\bibitem{deepseekmoe}
Damai Dai, Chengqi Deng, Chenggang Zhao, R.~X. Xu, Huazuo Gao, Deli Chen,
  Jiashi Li, Wangding Zeng, Xingkai Yu, Y.~Wu, Zhenda Xie, Y.~K. Li, Panpan
  Huang, Fuli Luo, Chong Ruan, Zhifang Sui, and Wenfeng Liang.
\newblock {DeepSeekMoE}: Towards ultimate expert specialization in
  mixture-of-experts language models.
\newblock {\em arXiv:2401.06066}, 2024.

\bibitem{daiqueue}
J.~G. Dai, Tianze Deng, Yueying Li, and Tianyi Peng.
\newblock Throughput-optimal scheduling algorithms for {LLM} inference and {AI}
  agents, 2025.
\newblock arXiv:2504.07347.

\bibitem{vsquant}
Steve Dai, Rangharajan Venkatesan, Mark Ren, Brian Zimmer, William~J. Dally,
  and Brucek Khailany.
\newblock {VS-Quant}: Per-vector scaled quantization for accurate low-precision
  neural network inference.
\newblock In {\em MLSys}, 2021.

\bibitem{microexponents}
Bita Darvish~Rouhani, Ritchie Zhao, Venmugil Elango, Rasoul Shafipour, Mathew
  Hall, Maral Mesmakhosroshahi, Ankit More, Levi Melnick, Maximilian Golub,
  Girish Varatkar, Lei Shao, Gaurav Kolhe, Dimitry Melts, Jasmine Klar, Renee
  L'Heureux, Matt Perry, Doug Burger, Eric Chung, Zhaoxia Deng, Sam Naghshineh,
  Jongsoo Park, and Maxim Naumov.
\newblock With shared microexponents, a little shifting goes a long way.
\newblock In {\em {ISCA}}, pages 1--13, 2023.

\bibitem{deepseekv2}
{DeepSeek-AI}.
\newblock {DeepSeek-V2}: A strong, economical, and efficient mixture-of-experts
  language model.
\newblock {\em arXiv:2405.04434}, 2024.

\bibitem{deepseekv3}
{DeepSeek-AI}.
\newblock {DeepSeek-V3} technical report.
\newblock {\em arXiv:2412.19437}, 2024.

\bibitem{gptq}
Elias Frantar, Saleh Ashkboos, Torsten Hoefler, and Dan Alistarh.
\newblock {OPTQ}: Accurate quantization for generative pre-trained
  transformers.
\newblock In {\em {ICLR}}, 2023.

\bibitem{marlin}
Elias Frantar, Roberto~L. Castro, Jiale Chen, Torsten Hoefler, and Dan
  Alistarh.
\newblock {MARLIN}: Mixed-precision auto-regressive parallel inference on large
  language models.
\newblock In {\em PPoPP}, pages 239--251, 2025.

\bibitem{glm5}
{GLM-5 Team}.
\newblock {GLM-5}: from vibe coding to agentic engineering, 2026.
\newblock arXiv:2602.15763.

\bibitem{queue}
Michael Gschwind.
\newblock {AI}: {It's} {All} {About} {Inference} {Now}.
\newblock {\em ACM Queue}, 23(2):40--78, 2025.
\newblock \url{https://doi.org/10.1145/3733701}.

\bibitem{mamba}
Albert Gu and Tri Dao.
\newblock {Mamba}: Linear-time sequence modeling with selective state spaces,
  2023.
\newblock arXiv:2312.00752.

\bibitem{liquidgemm}
Huanqi Hu, Bowen Xiao, Shixuan Sun, Jianian Yin, Zhexi Zhang, Xiang Luo,
  Chengquan Jiang, Weiqi Xu, Xiaoying Jia, Xin Liu, and Minyi Guo.
\newblock {LiquidGEMM}: Hardware-efficient w4a8 {GEMM} kernel for
  high-performance {LLM} serving.
\newblock In {\em {SC}}, pages 1619--1630, 2025.

\bibitem{tutel}
Changho Hwang, Wei Cui, Yifan Xiong, Ziyue Yang, Ze~Liu, Han Hu, Zilong Wang,
  Rafael Salas, Jithin Jose, Prabhat Ram, Joe Chau, Peng Cheng, Fan Yang, Mao
  Yang, and Yongqiang Xiong.
\newblock {Tutel}: Adaptive mixture-of-experts at scale.
\newblock In {\em MLSys}, 2023.

\bibitem{kingman1961}
J.~F.~C. Kingman.
\newblock The single server queue in heavy traffic.
\newblock {\em Mathematical Proceedings of the Cambridge Philosophical
  Society}, 57(4):902--904, 1961.

\bibitem{vllm}
Woosuk Kwon, Zhuohan Li, Siyuan Zhuang, Ying Sheng, Lianmin Zheng, Cody~Hao Yu,
  Joseph~E. Gonzalez, Hao Zhang, and Ion Stoica.
\newblock Efficient memory management for large language model serving with
  pagedattention.
\newblock In {\em {SOSP}}, 2023.

\bibitem{nemotron3ultra_nvfp4_modelopt_blog}
Seonghee Lee, Sachin Beldona, Carlo del Mundo, Chris Hoge, and Trenton Starkey.
\newblock Creating the {NVIDIA Nemotron 3 Ultra NVFP4} checkpoint with {NVIDIA
  Model Optimizer}.
\newblock NVIDIA Technical Blog, June 2026.
\newblock June 26, 2026.

\bibitem{alpaserve}
Zhuohan Li, Lianmin Zheng, Yinmin Zhong, Vincent Liu, Ying Sheng, Xin Jin,
  Yanping Huang, Zhifeng Chen, Hao Zhang, Joseph~E. Gonzalez, and Ion Stoica.
\newblock {AlpaServe}: Statistical multiplexing with model parallelism for deep
  learning serving.
\newblock In {\em {OSDI}}, pages 663--679, 2023.

\bibitem{awq}
Ji~Lin, Jiaming Tang, Haotian Tang, Shang Yang, Xingyu Dang, and Song Han.
\newblock {AWQ}: Activation-aware weight quantization for on-device {LLM}
  compression and acceleration.
\newblock In {\em MLSys}, 2024.

\bibitem{qserve}
Yujun Lin, Haotian Tang, Shang Yang, Zhekai Zhang, Guangxuan Xiao, Chuang Gan,
  and Song Han.
\newblock {QServe}: W4a8kv4 quantization and system co-design for efficient
  {LLM} serving.
\newblock In {\em MLSys}, 2025.

\bibitem{little1961}
John D.~C. Little.
\newblock A proof for the queuing formula: $l = \lambda w$.
\newblock {\em Operations Research}, 9(3):383--387, 1961.

\bibitem{finegrained2024}
Jan Ludziejewski, Jakub Krajewski, Kamil Adamczewski, Maciej Pi\'{o}ro,
  Micha{\l} Krutul, Szymon Antoniak, Kamil Ciebiera, Krystian Kr\'{o}l, Tomasz
  Odrzyg\'{o}\'{z}d\'{z}, Piotr Sankowski, Marek Cygan, and Sebastian Jaszczur.
\newblock Scaling laws for fine-grained mixture of experts.
\newblock In {\em {ICML}}, pages 33270--33288, 2024.

\bibitem{ludziejewski2025}
Jan Ludziejewski, Maciej Pi\'{o}ro, Jakub Krajewski, Maciej Stefaniak,
  Micha{\l} Krutul, Jan Ma{\l}a\'{s}nicki, Marek Cygan, Piotr Sankowski, Kamil
  Adamczewski, Piotr Mi{\l}o\'{s}, and Sebastian Jaszczur.
\newblock Joint {MoE} scaling laws: Mixture of experts can be memory efficient.
\newblock In {\em {ICML}}, pages 41056--41073, 2025.

\bibitem{helix}
Yixuan Mei, Yonghao Zhuang, Xupeng Miao, Juncheng Yang, Zhihao Jia, and Rashmi
  Vinayak.
\newblock {Helix}: Serving large language models over heterogeneous {GPUs} and
  network via max-flow.
\newblock In {\em {ASPLOS}}, pages 586--602, 2025.

\bibitem{mitra2026disaggregation}
Tiyasa Mitra, Ritika Borkar, Nidhi Bhatia, Shivam Raj, Hongkuan Zhou, Yan~Ru
  Pei, Vishwanath Venkatesan, Kyle Kranen, Ramon Matas, Dheevatsa Mudigere,
  Ritchie Zhao, Maximilian Golub, Arpan Dutta, Suresh Nambi, Sailaja Madduri,
  Dharmesh Jani, Brian Pharris, Itay Neeman, and Bita~Darvish Rouhani.
\newblock Beyond the buzz: A pragmatic take on inference disaggregation.
\newblock In {\em MLSys}, 2026.

\bibitem{nakamura2026}
Taishi Nakamura, Satoki Ishikawa, Masaki Kawamura, Takumi Okamoto, Daisuke
  Nohara, Jun Suzuki, and Rio Yokota.
\newblock Optimal sparsity of mixture-of-experts language models for reasoning
  tasks.
\newblock In {\em {ICLR}}, 2026.

\bibitem{schrodinger}
Milos Nikolic, Enrique~Torres Sanchez, Jiahui Wang, Ali~Hadi Zadeh, Mostafa
  Mahmoud, Ameer Abdelhadi, Kareem Ibrahim, and Andreas Moshovos.
\newblock Schrodinger's {FP}: Training neural networks with dynamic
  floating-point containers.
\newblock In {\em MLSys}, pages 60--73, 2024.

\bibitem{nvfp4blog}
{NVIDIA}.
\newblock Introducing {NVFP4} for efficient and accurate low-precision
  inference, 2025.
\newblock NVIDIA Technical Blog, June 24, 2025.
  \url{https://developer.nvidia.com/blog/introducing-nvfp4-for-efficient-and-accurate-low-precision-inference/}.

\bibitem{nvfp4}
{NVIDIA}.
\newblock Pretraining large language models with {NVFP4}, 2025.
\newblock arXiv:2509.25149.

\bibitem{cutlass}
{NVIDIA}.
\newblock {CUTLASS}: {CUDA} templates for linear algebra subroutines, 2026.
\newblock Version v4.4.2, as pinned by vLLM 0.26.0.
  \url{https://github.com/NVIDIA/cutlass}.

\bibitem{anyprecision}
Yeonhong Park, Jake Hyun, SangLyul Cho, Bonggeun Sim, and Jae~W. Lee.
\newblock Any-precision {LLM}: Low-cost deployment of multiple, different-sized
  {LLMs}.
\newblock In {\em {ICML}}, 2024.

\bibitem{qlm}
Archit Patke, Dhemath Reddy, Saurabh Jha, Haoran Qiu, Christian Pinto, Chandra
  Narayanaswami, Zbigniew Kalbarczyk, and Ravishankar Iyer.
\newblock Queue management for {SLO}-oriented large language model serving.
\newblock In {\em {ACM} Symposium on Cloud Computing (SoCC)}, pages 18--35,
  2024.

\bibitem{scaling}
Reiner Pope, Sholto Douglas, Aakanksha Chowdhery, Jacob Devlin, James Bradbury,
  Anselm Levskaya, Jonathan Heek, Kefan Xiao, Shivani Agrawal, and Jeff Dean.
\newblock Efficiently scaling transformer inference.
\newblock In {\em MLSys}, 2023.

\bibitem{vattention}
Ramya Prabhu, Ajay Nayak, Jayashree Mohan, Ramachandran Ramjee, and Ashish
  Panwar.
\newblock {vAttention}: Dynamic memory management for serving {LLMs} without
  {PagedAttention}.
\newblock In {\em {ASPLOS}}, pages 1133--1150, 2025.

\bibitem{mqa}
Noam Shazeer.
\newblock Fast transformer decoding: One write-head is all you need, 2019.
\newblock arXiv:1911.02150.

\bibitem{ladder}
Lei Wang, Lingxiao Ma, Shijie Cao, Quanlu Zhang, Jilong Xue, Yining Shi,
  Ningxin Zheng, Ziming Miao, Fan Yang, Ting Cao, Yuqing Yang, and Mao Yang.
\newblock {Ladder}: Enabling efficient low-precision deep learning computing
  through hardware-aware tensor transformation.
\newblock In {\em {OSDI}}, 2024.

\bibitem{welsh2003}
Matt Welsh and David Culler.
\newblock Adaptive overload control for busy internet servers.
\newblock In {\em 4th {USENIX} Symposium on Internet Technologies and Systems
  ({USITS})}, 2003.

\bibitem{roofline}
Samuel Williams, Andrew Waterman, and David Patterson.
\newblock Roofline: An insightful visual performance model for multicore
  architectures.
\newblock {\em Communications of the ACM}, 52(4):65--76, 2009.

\bibitem{smoothquant}
Guangxuan Xiao, Ji~Lin, Mickael Seznec, Hao Wu, Julien Demouth, and Song Han.
\newblock {SmoothQuant}: Accurate and efficient post-training quantization for
  large language models.
\newblock In {\em {ICML}}, pages 38087--38099, 2023.

\bibitem{flashinfer}
Zihao Ye, Lequn Chen, Ruihang Lai, Wuwei Lin, Yineng Zhang, Stephanie Wang,
  Tianqi Chen, Baris Kasikci, Vinod Grover, Arvind Krishnamurthy, and Luis
  Ceze.
\newblock {FlashInfer}: Efficient and customizable attention engine for {LLM}
  inference serving.
\newblock In {\em MLSys}, 2025.

\bibitem{orca}
Gyeong-In Yu, Joo~Seong Jeong, Geon-Woo Kim, Soojeong Kim, and Byung-Gon Chun.
\newblock {Orca}: A distributed serving system for transformer-based generative
  models.
\newblock In {\em {OSDI}}, pages 521--538, 2022.

\bibitem{yun2024inference}
Longfei Yun, Yonghao Zhuang, Yao Fu, Eric~P. Xing, and Hao Zhang.
\newblock Toward inference-optimal mixture-of-expert large language models,
  2024.
\newblock arXiv:2404.02852.

\bibitem{zhao2025}
Guoliang Zhao, Yuhan Fu, Shuaipeng Li, Xingwu Sun, Ruobing Xie, An~Wang,
  Weidong Han, Zhen Yang, Weixuan Sun, Yudong Zhang, Chengzhong Xu, Di~Wang,
  and Jie Jiang.
\newblock Towards a comprehensive scaling law of mixture-of-experts, 2025.
\newblock arXiv:2509.23678.

\bibitem{atom}
Yilong Zhao, Chien-Yu Lin, Kan Zhu, Zihao Ye, Lequn Chen, Size Zheng, Luis
  Ceze, Arvind Krishnamurthy, Tianqi Chen, and Baris Kasikci.
\newblock {Atom}: Low-bit quantization for efficient and accurate {LLM}
  serving.
\newblock In {\em MLSys}, 2024.

\bibitem{sglang}
Lianmin Zheng, Liangsheng Yin, Zhiqiang Xie, Chuyue Sun, Jeff Huang, Cody~Hao
  Yu, Shiyi Cao, Christos Kozyrakis, Ion Stoica, Joseph~E. Gonzalez, Clark
  Barrett, and Ying Sheng.
\newblock {SGLang}: Efficient execution of structured language model programs.
\newblock In {\em NeurIPS}, 2024.
\newblock arXiv:2312.07104.

\bibitem{distserve}
Yinmin Zhong, Shengyu Liu, Junda Chen, Jianbo Hu, Yibo Zhu, Xuanzhe Liu, Xin
  Jin, and Hao Zhang.
\newblock {DistServe}: Disaggregating prefill and decoding for
  goodput-optimized large language model serving.
\newblock In {\em {OSDI}}, pages 193--210, 2024.

\end{thebibliography}
\end{document}